\pdfoutput=1
\documentclass[a4paper, 10pt, conference]{ieeeconf}
\usepackage{FG2024}
\usepackage{graphicx}

\FGfinalcopy

\IEEEoverridecommandlockouts
\usepackage{graphics}
\usepackage{epsfig}
\usepackage{mathptmx}
\usepackage{times}
\usepackage{amsmath}
\usepackage{amssymb}

\def\FGPaperID{0082}

\title{\LARGE \bf
Lip and speech synchronization using supervised contrastive learning and cross-modal attention
}

\author{\parbox{16cm}{\centering
    {\large Munender Varshney,  Mayurakshi Mukherji,  Senthil raja G,  Ananth Ganesh,  Kingshuk Banerjee}\\
    {\normalsize
    R\&D Centre, Hitachi India Pvt Ltd, Bangalore, India\\
    \{munender.varshney, mayurakshi.mukherji, senthil.raja, ananth.ganesh, kingshuk.banerjee\}@hitachi.co.in}}
    \thanks{\copyright~2024 IEEE. Personal use of this material is permitted. Permission from IEEE must be obtained for all other uses, in any current or future media, including reprinting/republishing this material for advertising or promotional purposes, creating new collective works, for resale or redistribution to servers or lists, or reuse of any copyrighted component of this work in other works. Accepted at the 18th IEEE International Conference on Automatic Face and Gesture Recognition (FG 2024).}%
}

\begin{document}

\ifFGfinal
\thispagestyle{empty}
\pagestyle{empty}
\else
\pagestyle{plain}
\fi
\maketitle

\begin{abstract}
The temporal consistency between audio and video is of utmost concern for understanding the lip movements and the corresponding speech content. Learning this temporal relationship between the video and audio can be used for classification, detection, or generation purposes. So, identifying if both the modalities are temporally consistent or not i.e., synchronization detection of modalities, is a very crucial problem that can be used to solve various downstream tasks. In this work, we are learning the temporal correlation/mapping between a speaker's speech and the sequence of lip movement in an unconstrained and large vocabulary to identify if both are synchronized. We model the frame sequence using an encoder network and use cross-attention between the frame sequences and audio to learn the embeddings jointly. We learn temporal synchronization using supervised contrastive learning with a hard negative sampling strategy for differentiating the embedding of two modalities with different alignments while improving the similarity for temporally aligned ones. We have trained our model on the LRS2 and a dataset of singing voices to evaluate synchronization tasks in an unconstrained natural setting. Extensive evaluation using qualitative metrics shows that our method outperforms on Acappella dataset by a good margin of more than 1.5\% and 0.5 \% on LRS2 across a frame count of 5 with the state-of-the-art model.
\end{abstract}

\section{INTRODUCTION}
\label{sec:intro}

Video quality is often impacted by distortions throughout the video processing pipeline, causing human-detectable synchronization issues between audio and visual streams which affect user experience. The detachable offset is noticeable at a threshold of around -125ms (the audio lags video) to +45ms (the audio leads video) to an average viewer \cite{bt1998relative} which can be due to stochastic uncertainty of the recording equipment, network issues particularly evident in talking face videos where lip movements don't align with speech content. Addressing this challenge of synchronization detection is crucial for various applications, including video-on-demand, live-streaming, deep fake detection, and more.

Previous attempts at automated audio-video synchronization detection include end-to-end training of two-stream networks \cite{korbar2018cooperative, chung2017out}. Notably, Chung \emph{et. al.} \cite{chung2017out} develop SyncNet which employs contrastive learning to train a two-stream network for lip-sync detection. Another work Perfect Match (PM) \cite{chung2019perfect} does multi-way matching between embeddings of two modalities to optimize the relative similarity using contextual information. At test time, both use the trained network to generate the feature embeddings, and a sliding window is used to calculate the similarities between embeddings of the audio-video pair. The sync offset is determined from the window with maximum similarity.

Inspired by the current success of transformer models in natural language processing, these models are used to solve problems in domains like audio, image, and video \cite{chen2022multimodal,vaswani2017attention,kadandale2022vocalist}. The transformer learns a powerful representation using its attention mechanism as compared to CNNs. Thus, VocaLiST \cite{kadandale2022vocalist} uses transformers to learn the temporal synchronization between audio and video by using a cross-head attention mechanism among the two given modalities. In this work, we propose to build on the top of VocaLiST \cite{kadandale2022vocalist} by incorporating supervised contrastive learning \cite{khosla2020supervised} based approach to learn the temporal correlation between the sequence of lip movement with speech. We used the existing transformer-based model to extract embeddings from different cross-head attention modules and trained our model to have high similarity only when the audio and video are in sync. We also proposed a random sampling strategy of mixing positive, negative, and hard negative examples to improve the supervised contrastive learning approach. We have evaluated our model on Acappella \cite{montesinos2021cappella} and LRS2 datasets \cite{Afouras18c} for the task of synchronization. It outperforms state-of-the-art evaluation metrics for the Acappella dataset by approx 1.5 \% and 0.5 \% on LRS2 having a large vocabulary in an unconstrained setting.

\section{Related Work}

Audio-video synchronization problem has been addressed by many researchers. Lewis \emph{et al.} \cite{lewis1991automated} uses a proxy task of phoneme recognition through linear prediction from audio to associate with a sequence of lip movement. Another work by Morishima \emph{et al.} \cite{morishima2002audio} uses viseme to phoneme mapping for synchronization where various face parameters are classified into visemes. There are few approaches similar to these but they implicitly classify the speech into phonemes \cite{mcallister1997lip,koster1994automated}. Specifically, this work focuses on finding the correlation between face parameters such as jaw shape and position with the FFT of the speech signal.

With the advancement of deep learning, various problems have been addressed in image, video, text, and speech \cite{zhang2021dive,vaswani2017attention,szegedy2017inception}. There is a growing interest in improving solutions by leveraging multi-modal data. A joint embedding is learned for the two modalities using a two-stream network and fusing the same at a level such as mid, early, and late fusion \cite{korbar2018cooperative,chung2017out}. The first end-to-end network is proposed by Chung \emph{et al.} \cite{chung2017out} which uses contrastive learning to train the network. Follow-up work extends the idea to find the perfect match by multi-way matching between the embeddings of audio and video \cite{chung2019perfect}. Another follow-up work \cite{kim2021end}, directly predicts the offset between audio-video conditioned on cross-similarity. The audio-video based synchronization has been used as an auxiliary task for learning audio and video representation \cite{owens2018audio,korbar2018cooperative,patrick2020multi}. The paper \cite{khosravan2019attention} has used cross-attention audio-visual synchronization. Another work investigates the mismatch of event detection between audio-video to detect the synchronization errors \cite{ebeneze2021detection}.

The attention model \cite{vaswani2017attention} was initially used in natural language processing and its application but due to the astonishing results, these attention model/transformer are investigated for other modalities such as vision Transformer \cite{han2022survey} for image. Chen \emph{et al.} \cite{chen2021audio} introduced AVST or Audio-Video Sync Transformer that provides a generalized solution for synchronization over various sound classes found in in-the-wild videos. They propose a sync transformer module that helps in learning cross-modal relations between the two modalities. Another recent work, VocaLiST \cite{kadandale2022vocalist} offers an improvement over AVST by using multiple such sync transformers learning audio-to-video, video-to-audio, and hybrid correlations. Another work \cite{chen2022multimodal}, uses the knowledge distillation method to reduce the number of parameters in the VocaLiST transformer-based model. Although the above modifications show improvement in audio-video synchronization, they do not explore sampling strategies for contrastive learning. Few works, uses the automatic synchronization for a better generation of face \cite{gupta2023towards,shen2023sd,park2022synctalkface} and speech \cite{Niu_2023_ICCV} quality.

\section{Model Architecture}

In this work, We built on the top of VocaLiST \cite{kadandale2022vocalist} which uses multiple cross-model attention-based transformers to learn various correlations such as audio-to-video, video-to-audio, and hybrid. We have explored supervised contrastive learning \cite{khosla2020supervised} with hard negative samples to improve the performance of the synchronization detection task. The training of the model is performed with supervised contrastive learning to learn the detailed temporal correlation between two modalities. The input data to the model is multi-modal where one input stream is a sequence of frames and another one is the speech. Video is the first input modality, i.e., a sequence of frames consisting of lip movement, which is represented as $ {F_1, F_2, F_3 ..., F_t} $ where t represents the number of frames. These images are cropped around the mouth region with dimensions of $3 \times 48 \times 96 \times t_v $ and used as an input to the video encoder of 3D convolutional layers stacked over each other. Their output features are then used as input to the both cross-modal transformer encoders audio to video unit and video to audio unit. On the other side, the speech modality, having a sampling rate of 16kHz is represented in mel-spectrogram feature space of dimension $ 1 \times 80 \times t_a$, which is obtained with the help of 80 mel fliterbanks and window size of 800. The mel-spectrogram feature is then passed to an audio encoder having 2D convolutional layers stacked over each other. The audio encoder output features conserve the temporal resolution with a dimension of $512 \times t_a $.

\begin{figure}[thpb]
	\centering
	\includegraphics[width=0.33\textwidth]{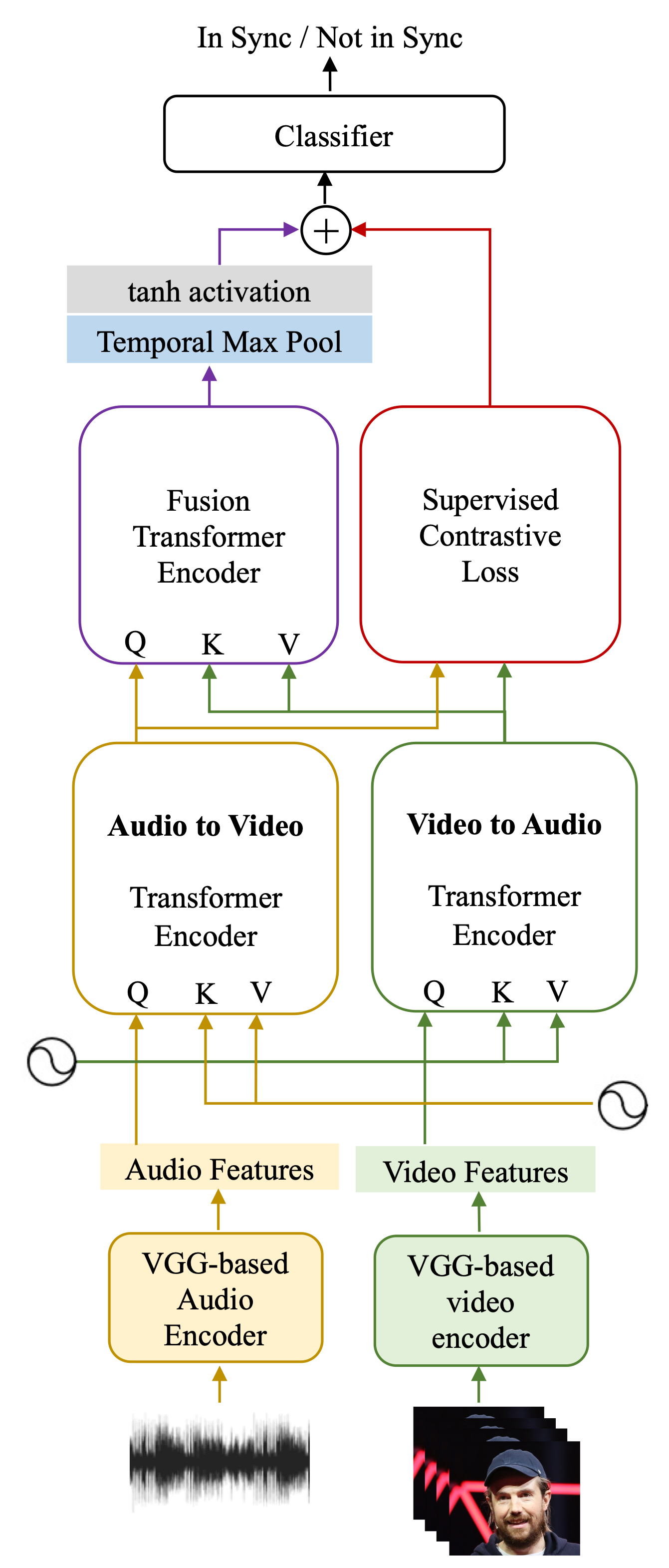}
	\caption{Network architecture of our lip synchronization detector}
	\label{figurelabel}
\end{figure}

The initial output representation from each encoder is specific to the given modality. Our cross-model transformers use these embeddings as input with the audio feature as query and the visual feature as the key and value for audio to video transformer encoder unit in the figure \ref{figurelabel}. On the other hand video to audio transformer uses visual features as the query and audio as the key and value. The top hybrid fusion transformer thus takes the output of audio to video transformer as the query and output from another unit as key and value. The resulting features from both the transformer units are also used to calculate the supervised contrastive loss and the final output is the sum of both the loss functions. Finally, there is a fully connected layer acting as a classifier which outputs a score indicating if the voice and lip motion are synchronized or not (detection).

\section{Training}
Training the above network framework is equivalent to minimizing loss functions. The cross-entropy loss is applied to the output of the hybrid fusion transformer for classifying if the modalities are in-sync and out-sync. Further, to detect synchronization, we need to differentiate the embeddings of lip-movement sequences and speech of varying timestamps for better classification. So, we need a loss function to differentiate the temporal content between the two modalities by making their embeddings closer for the same timestamp and pushing apart the feature embedding of speech and lip-movement sequence with varying timestamps. This can be performed by exploiting supervised contrastive learning \cite{khosla2020supervised} which reduces the distance between embeddings with the same label and pulls apart for different labels in cross modalities by exploiting multiple positive and negative samples corresponding to an anchor using augmentation.

A fixed set of five frames is taken from a video for adequate temporal context at training time using random sampling and marked as an anchor. The positive pair is chosen from the temporally aligned audio to make a set of positive audio and video pairs. The corresponding set of negative samples is chosen from the video using random sampling from the audio which is not temporally aligned with the video. First, we take audio misaligned with the visual frames but having an overlap also termed as hard negative while the other set has no overlap in the temporal domain with the video frame sequence and hence termed as soft negative. The dataset can be represented as $ \mathcal{D} = \{ (a_1, v_1, y_1), ..., (a_n, v_n, y_n)\} $ where $ a_i $, and $ v_i $ denote audio and the visual sample in $ i^{th} $ example and $y_i \in \{ 0,1\}$ represent the label to indicate if both are in sync ( $ y_i = 0 $ ) and vice versa. These samples are then augmented for the supervised contrastive learning approach with multiple positive and negative pairs corresponding to a single anchor.

The supervised contrastive loss proposed in \cite{khosla2020supervised} is applied to the output features of cross-model transformer encoder which take modality-preserving embeddings from the VGG 2D and 3D CNN models for audio and video respectively. These transformers are used to learn a joint cross-modal relationship between the embedding of audio and video sequences. This cross-modal relationship thus exploits the temporal synchronization using supervised contrastive learning with hard negative examples at the same time. We have used Adam optimizer \cite{kingma2014adam} with an initial learning rate of $ 5e-5 $ and reduced the same in every epoch using an exponential rate scheduling technique with a factor of $\gamma =0.8 $. The model is trained by initializing using the VocaLiST \cite{kadandale2022vocalist} model and validation data is used to produce the best model.

\subsection{Contrastive learning with hard negatives}
The supervised contrastive learning method was introduced by Khosla \emph{et. al.} in \cite{khosla2020supervised} where the paper proposed to use multiple positive samples instead of one positive sample in triplet loss and self-supervised contrastive learning \cite{ericsson2022self,owens2018audio,korbar2018cooperative,patrick2020multi}. Specifically, the previous approaches use one positive and a corresponding randomly selected one negative sample such as triplet loss while contrastive learning uses one positive and multiple negative samples for each anchor. The supervised contrastive approach not only learns representation using the contrastive loss, but it also exploits label information to sample positive examples besides the use of augmentations.

The input batch of audio-video embedding pairs is augmented twice to obtain two copies of the same batch and both are encoded through an encoder network to get a normalized embedding. The encodding is then passed to a projection network to compute the supervised contrastive loss which helps in learning closer embedding for audio and video of the same timestamp and a distant embedding for the one having a varying timestamp to preserve that implicit structure. The loss function used is given in the equation below
\begin{equation}
	\mathcal{ L}_{sup }= \sum_{i \in I} \mathcal{ L}_{sup}^i = \sum_{i \in I} \frac{ - 1}{ \big| P(i) \big| } \sum_{p \in P(i) } \log \frac{ \textit{exp} ( z_i \cdot z_{p} / \tau ) } { \sum_{a \in A(i))} \textit{exp} ( z_i \cdot z_{a} / \tau ) }
\end{equation}

which is a generalization of self-supervised contrastive loss to handle an arbitrary set of positive examples. $P(i) \equiv {p \in A(i): \tilde{y}_p = \tilde{y}_i}$ represents the set of all positives in the multiviewed batch different from $i $, and the cardinality is represented as $ |P (i)| $.

Temporal synchronization is a much harder problem than semantic correspondence as it needs to determine if the audio and visual samples are temporally aligned in addition to semantic coherence. To simplify the learning process, we proposed to adopt the strategy of getting an advantage from a set of hard negative and soft negative examples where hard negative represents the partially overlapping examples. We sample both categories of examples randomly and pair them equally with anchors to learn the better representation of out-of-sync visual segments and the audio in the same video. Adding these examples forces the network to learn appropriate temporally sensitive features that can distinguish the synchronization from audio and video streams besides the semantic correspondence.

\subsection{Joint Learning}
Our model uses two sets of loss, one is cross entropy and the other is supervised contrastive loss to detect the synchronization between audio and video. Thereof, we jointly learn cross-modal attention-based feature representation for temporal synchronization by minimizing the joint loss defined in the equation as given below:
\begin{equation}
	\mathcal{L}_{joint} = \lambda_1 \mathcal{L}_{cross } + \lambda_2 \mathcal{L}_{cont}
\end{equation}

Here $ \lambda_i $ are various hyper-parameters corresponding to both loss functions such as cross-entropy and supervised contrastive loss. The value of these hyperparameters is determined using a validation dataset and the best-reported values of these parameters are $0.8 $ and $0.2 $. We have also performed an ablation study on the LRS2 dataset with traditional contrastive loss, supervised contrastive loss, and hard negative sampling.

\section{Experimental Results}
We have done an extensive investigation on the lip synchronization problem by evaluating our proposed model on Acappella \cite{montesinos2021cappella} and LRS2 datasets \cite{Afouras18c}. The method is compared against various baselines such as SyncNet \cite{chung2017out}, Perfect match (PM) \cite{chung2019perfect}, AVST \cite{chen2021audio} and VocaList \cite{kadandale2022vocalist}.

\subsection{Datasets}
The two publicly available benchmark datasets for audio-video sync detection are LRS2 \cite{Afouras18c} and Acappella \cite{montesinos2021cappella}. The former LRS2 has only English speakers and has a very large unconstrained vocabulary. The preprocessed LRS2 dataset provides the face of the speaker cropped from the videos and their corresponding audios as performed in \cite{wav2lip}. The dataset consists of 96,318 pretrain videos and 45,839 videos for training while 1,082 videos are reserved for validation and the remaining 1,243 for testing. We train our model on the `pretrain' split subset and use the validation set for selecting the best model. Next, the final evaluation is then performed on the test video set using the evaluation protocol described in the next section.

\begin{table}[htbp]
	\centering
	\caption{Results on LRS2 dataset with varying number of frames.}
	\resizebox{\columnwidth}{!}{\begin{tabular}{|c|c|c|c|c|c|}
			\hline
			Models & 5 (0.2s) & 7 (0.28s) & 9 (0.36s) & 11 (0.44s) & 13 (0.52s) \\
			\hline
			SyncNet \cite{chung2017out} & 75.8 & 82.3 & 87.6 & 91.8 & 94.5 \\
			PM \cite{chung2019perfect} & 88.1 & 93.8 & 96.4 & 97.9 & 98.7 \\
			AVST \cite{chen2021audio} & 92.0 & 95.5 & 97.7 & 98.8 & 99.3 \\
			VocaLiST \cite{kadandale2022vocalist} & 92.8 & 96.7 & 98.4 & 99.3 & 99.6 \\
			VocaLiST(Cont) & 92.88 & 96.70 & 98.46 & 99.37 & 99.64 \\
			VocaLiST(SupCont) & 93.02 & 96.97 & 98.66 & 99.45 & 99.68 \\
			VocaLiST(Hard -ve) & 92.98 & 97.04 & 98.68 & 99.43 & 99.67 \\
			Our model & 93.23 & 97.16 & 98.84 & 99.51 & 99.71 \\
			\hline
	\end{tabular}}
	\label{lrs2}
\end{table}

The other publically available dataset is Acappella \cite{montesinos2021cappella} which has videos of the person singing a song. This dataset has a recording of persons performing solo singing spanning four different languages for a length of 46 hours. All videos in the dataset are manually selected from YouTube by ensuring that the same are synchronized to visual observations while an automatic way of synchronization is used for the LRS2 dataset. We evaluate the model on an unseen-unheard subset consisting of evenly distributed 83 song performances across each of the language and gender categories.

\subsection{Evaluation protocol}
The evaluation protocol used in the baseline method is used for a fair comparison. Humans can also distinguish a synchronized video from an unsynchronised one if the temporal offset is in the $\pm$1 frame. So, synchronization is correct for the same offset range. Hence, we find the index of maximum correspondence between the features of 5 frames and the audio embedding set in the range of $\pm$15 frame range. Although the model is trained on 5 frames, the evaluation can be performed on a larger length of video as the 5 frames can be non-informative. The evaluation on larger input is done by averaging the correspondence scores of 5-frame sets within the evaluation window to get the offset, leading to better accuracy. In the paper, \cite{chen2021audio}, a strategy to train the model on a larger context window size leads to better performance than averaging in the same context window.

\begin{table}[htbp]
	\centering
	\caption{Results on Acappella with the varying number of frames.}
	\resizebox{\columnwidth}{!}{\begin{tabular}{|c|c|c|c|c|c|c|}
			\hline
			Models & Var & 5 (0.2s) & 10 (0.4s) & 15(0.6s) & 20 (0.8s) & 25 (1s) \\
			\hline
			SyncNet* \cite{prajwal2020lip} & N & 57.7 & 63.9 & 69.9 & 75.1 & 78.7 \\
			SyncNet* \cite{prajwal2020lip} & Y & 57.7 & 65.9 & $ - $ & $ - $ & 73.6 \\
			VocaLiST \cite{kadandale2022vocalist} & N & 58.8 & 65.4 & 71.6 & 76.5 & 80.5 \\
			VocaLiST \cite{kadandale2022vocalist} & Y & 58.8 & 66.4 & $ - $ & $ - $ & 85.2 \\
			Our model & N & 59.7 & 67.3 & 72.8 & 77.8 & 86.4 \\
			\hline
	\end{tabular}}
	\label{Acappella}
\end{table}

The Acappella dataset consists of singing songs where detecting the out-of-sync for an offset of less than 5 is a laborious task because of sustained vowel sounds. Thus, we consider the correct estimation of synchronization if the prediction of audio-visual correspondence is within the range of $\pm 5$ frame with respect to the ground truth.

\subsection{Results and discussion}
The performance of our model on LRS2 datasets \cite{Afouras18c} and Acappella \cite{montesinos2021cappella} for lip synchronization task is shown in the table \ref{lrs2} and \ref{Acappella} respectively. The accuracy is compared for multiple context windows from a range of 5 to 13 frames which shows consistent increment for all models with the window size while the rate of improvement reduces. Our model outperforms all the models across all sizes of windows for the LRS2 dataset as shown in table \ref{lrs2}. Also, the VocaList \cite{kadandale2022vocalist} trained on LRS2 is directly applied to the Acappella dataset and reported in table \ref{Acappella}. The Var variable indicates the model is trained on the same length context window as used in testing. We can observe from the table that accuracy in singing is lower than in speech, even the tolerance of larger offset shows that synchronization is a harder task.

Also, with larger context window gives a better improvement compared to speech, and the best results are achieved for the 1s-length window. This can be also noticed that VocaList \cite{kadandale2022vocalist} trained on LRS2 generalizes well for singing with a large context window. We hypothesize that the performance across both the datasets and window size is due to the supervised contrastive loss with hard negative examples which helps to distinguish a pair of temporally closer samples easily as shown by the performance improvement throughout.

The table \ref{lrs2} shows few of the abailation results. The initial experiment was done with the addition of traditional contrastive loss in the VocaLiST model ( VocaLiST(Cont)) which shows comparable results. On the other hand, we also used VocaLiST(SupCont) and VocaLiST(Hard -ve) which show a consistent improvement over the VocaLiST model due to the addition of supervised contrastive loss and hard negative sampling respectively. In our final model, we combine the supervised contrastive loss with hard negative sampling which further improves the results.

\section{Conclusions}

We have proposed to use supervised contrastive learning with a random sampling method for hard negative examples to improve the cross-attention-based multimodal transformer model for the synchronization task. The exploitation of multiple positive and a combination of negative and hard examples in supervised contrastive learning helps the model to learn a discriminator for temporal synchronization. Our model outperforms state-of-the-art approaches on a singing Acappella dataset by more than 1.5 \% while surpassing the accuracy on large-scale benchmark dataset LRS2 having an unconstrained, large vocabulary.

{\small
\bibliographystyle{ieee}
\bibliography{main}
}

\end{document}